\documentclass[ASNA,twocolumn]{USG} 
\usepackage{anyfontsize} %
\usepackage{colortbl}   
\usepackage{xcolor}     
\usepackage{capt-of}
\graphicspath{{./images/}}
\articletype{ORIGINAL ARTICLE}%
\received{---}
\revised{---}
\accepted{---}
\journal{}
\volume{0}
\copyyear{}
\startpage{1}
\articledoi{}

\hypersetup{pdftitle={Explainable Multiclass Classification of Hematological Malignancies with Quantitative Attribution Analysis}}
\makeatletter
\def\head@headings@def#1{\vbox{\vskip3.5mm\hrule width \textwidth height .5pt\kern4pt\hbox to \textwidth{#1\dummyalphabet}}}
\def\head@titlepage@def#1#2{\hbox to \textwidth{\rhlogo\hfil}}
\def\oddfoot@titlepage@info{\head@headings@def{\pagenumfont\hfill\thepage\ of \@LastPg}}
\def\evenhead@headings@info{\head@headings@def{\evenpage@headings@def\hfill}}%
\makeatother
\begin{document}
\title{Explainable Multiclass Classification of Hematological Malignancies with Quantitative Attribution Analysis}

\author[1]{Rubab Tahir}
\author[1]{Muhammad Afzaal}
\author[1]{Minahil Shahzad}
\author[1]{Rabail Asghar}
\Newlabel{1}{1}\Newlabel{2}{2}\Newlabel{3}{3}
\author[2]{Junaid Akram}
\author[3]{Zaheer Ahmad}
\authormark{Tahir et al.}
\titlemark{Explainable Deep Learning in Hematological Microscopy}
\address[1]{Department of Computer Science, COMSATS University Islamabad, Lahore Campus, Pakistan}
\address[2]{School of Computer Science, University of Nottingham Ningbo China (UNNC), Ningbo, China}
\address[3]{School of Computer Science and Technology, Huazhong University of Science and Technology, Wuhan, China}
\renewcommand{\jmkaddress}{\hsize=\textwidth\addressfont
\textsuperscript{1}Department of Computer Science, COMSATS University Islamabad, Lahore Campus, Pakistan\par
\noindent\textsuperscript{2}School of Computer Science, University of Nottingham Ningbo China (UNNC), Ningbo, China\par
\noindent\textsuperscript{3}School of Computer Science and Technology, Huazhong University of Science and Technology, Wuhan, China\par
}
\corres{Rabail Asghar (\email{rabailasghar@cuilahore.edu.pk})}
\abstract[ABSTRACT]{Microscopic classification of hematological malignancies relies on the identification of distinctive cellular and tissue morphological features. Although deep learning has advanced automated hematological image classification, the morphological complexity of different malignancies and the interpretability of model predictions remain important challenges. This study presents an integrated deep learning framework for multiclass classification of hematological malignancies and quantitative assessment of model explanations. A dataset comprising 32,715 microscopic images from five public collections was organized into seven categories encompassing leukemia, lymphoma, multiple myeloma, and healthy blood cells. Three pretrained convolutional neural networks, GoogLeNet, ResNet-50, and EfficientNet-B0, were evaluated through stratified three-fold cross-validation followed by held-out testing. Among the three architectures, ResNet-50 achieved the highest classification accuracy (98.68\%) and macro-averaged F1 score (98.49\%) on 4,909 test images, outperforming GoogLeNet (97.17\%) and EfficientNet-B0 (96.64\%) in overall accuracy. ResNet-50 also attained the highest F1 score across all seven categories. To examine the faithfulness of model explanations, Grad-CAM, Grad-CAM++, LIME, and SHAP-BPT were quantitatively evaluated using insertion and deletion metrics on a class-balanced subset of 175 test images. SHAP-BPT achieved the highest mean insertion AUC for GoogLeNet (0.8857) and ResNet-50 (0.8355), whereas Grad-CAM achieved the highest value for EfficientNet-B0 (0.8688). SHAP-BPT consistently yielded the lowest mean deletion AUC across all three architectures. These findings demonstrate the effectiveness of ResNet-50 for multiclass hematological image classification and highlight the dependence of attribution faithfulness on the underlying architecture and evaluation criterion.}
\historydates{}
\renewcommand{\abstractfont}{\rmfamily\fontsize{8.8}{10.63}\selectfont}
\adjtitleskip=5pt
\maketitle
\section{Introduction}
The morphological assessment of hematological malignancies draws on features of individual cells and on the distribution of those cells within a specimen. In blood smears, nuclear shape, chromatin distribution and cytoplasmic appearance help identify cellular phenotypes whose relative abundance can inform leukemia subtyping~\cite{chainani}. In tissue sections, the spatial arrangement of cells provides additional information for distinguishing lymphoma subtypes~\cite{ogundokun}. The amount of diagnostic information available to an image classifier therefore depends on the field of view. A microscopic field may preserve fine nuclear detail yet contain few of the cells that characterize the specimen as a whole~\cite{dasdelen}. Variation in the composition of individual fields can consequently affect the classification of images that share a reference diagnosis.

Pooling images from several collections introduces variation in the labels assigned to microscopic fields as well as in their appearance. In the present study, for example, chronic leukemia in blood smears and chronic lymphocytic leukemia in tissue sections constitute distinct image categories despite potential overlap in their clinical definitions. Differences in staining, illumination and acquisition conditions can also distinguish images from different laboratories~\cite{salehi}. When each collection contributes only a subset of the categories, these visual cues may help a classifier distinguish sources even if it frequently confuses related categories within a collection. The impact of this confusion on overall accuracy depends on the frequency of the affected classes. In particular, a small fraction of images from a common category assigned to a less prevalent one, such as multiple myeloma, can substantially reduce precision for the latter. Class-specific estimates and the direction of individual errors are therefore essential to interpreting differences in overall performance.

The distinction between the reference label and the predicted class also guides the interpretation of visual explanations.\enlargethispage{3pt} When a network assigns a leukemia image to multiple myeloma, an attribution map for the predicted class identifies regions associated with the myeloma score. A map for the reference class describes the same field in relation to a different prediction target. Even with the target held constant, attribution methods may differ in the importance assigned to individual cells, neighboring structures and background. Assessing the resulting explanations requires distinguishing the spatial correspondence of highlighted regions with visible morphology from the sensitivity of the classifier to those regions~\cite{ashik,rise}. Insertion and deletion tests measure this sensitivity by progressively restoring or masking regions in order of attributed importance. Restoring a region to a blurred field measures the recovery of the predicted-class probability in the presence of limited contextual information. Masking that region in the original field measures the extent to which the remaining structures sustain the prediction. The relative performance of attribution methods can therefore vary with the perturbation criterion~\cite{gomez,gevaert}.

The present study examined how consistently three convolutional neural networks distinguished seven hematological image categories and how faithfully visual explanations identified the regions supporting each prediction. Class-specific comparisons assessed whether differences in overall accuracy reflected consistent gains across categories or were concentrated in particular malignancies. Examining the direction of errors between categories allowed losses in recall for one class to be related to losses in precision for another. The attribution analysis extended this comparison to the image regions associated with the class assigned by each network, including instances in which that assignment differed from the reference label. For each network, the analysis compared the ability of four attribution methods to identify regions whose restoration increased the predicted-class probability and whose removal reduced it. Agreement between the resulting rankings indicated how consistently the two criteria favored the same methods.

\section{Related work}
\begingroup
\setlength{\parskip}{2.5pt}
Research on automated hematological classification has progressed from identifying individual cell types to inferring disease categories from populations of cells. The distinction between these tasks is central to interpreting performance in microscopic fields, where a single disease label may encompass several cellular phenotypes. Matek et al.~\cite{matekblast} trained a convolutional neural network on more than 18,000 annotated peripheral blood leukocytes to distinguish cell types and recognize blasts in acute myeloid leukemia. Their subsequent study extended cell recognition to a broader range of morphological phenotypes in bone marrow aspirates~\cite{matekmarrow}. At the disease level, Baby et al.~\cite{baby} evaluated eight EfficientNet variants and ensemble voting for binary lymphocytic leukemia detection. Features that separate leukemic from healthy cells in this setting may be shared by several malignancies, leaving their contribution to classification among related diseases uncertain.

The transition from cell recognition to disease classification changes the interpretation of class imbalance. In a collection of annotated cells, the frequency of a phenotype can be estimated directly, whereas the number of fields assigned to a disease category provides little information about the abundance of that phenotype within each field. At the cellular level, the ability to recognize an uncommon phenotype depends on the detail retained in each image and the number of representative examples available during training. Zonyfar and Kim~\cite{cab} investigated the sensitivity of leukocyte classification to image resolution using a convolutional attention network with bidirectional recurrent layers. Aydin Atasoy and Al Rahhawi~\cite{caps} evaluated pretrained feature extractors coupled to capsule networks for imbalanced bone marrow cell populations. At the level of a smear, the distribution of these populations can itself provide information about the disease category.

Smear-level models have incorporated this information through explicit estimates of cellular composition or learned contributions from individual cells. Chainani et al.~\cite{chainani} used the distribution of predicted cell types as input to a second-stage classifier for acute myeloid leukemia subtyping. In CAREMIL, Singi et al.~\cite{singi} assigned attention weights to individual cell representations, allowing cells of the same phenotype to contribute unequally to a slide-level prediction. The value of either approach depends on the presence of informative cells in the sampled material. In a large diagnostic laboratory cohort, Dasdelen et al.~\cite{dasdelen} found that performance across hematological malignancies varied with the visibility of disease-associated abnormalities in peripheral blood. Wang et al.~\cite{wang} extended the available evidence by combining peripheral blood smears, bone marrow aspirates and recent chemotherapy exposure in an eight-class hierarchical model. Even with these complementary inputs, the reported F1 scores on the full test set were 0.45 for lymphoma and 0.97 for multiple myeloma.

Such differences across diseases must be interpreted in relation to the specimen examined and the alternative labels available to the classifier. In a balanced collection of 5,000 tissue images per category, Ogundokun et al.~\cite{ogundokun} reported 99.04\% accuracy using autoencoder features and stacked classifiers to distinguish chronic lymphocytic leukemia/small lymphocytic lymphoma, follicular lymphoma and mantle cell lymphoma. The study estimated the frequency of confusion within a defined group of lymphoid malignancies. Including images of leukemia, multiple myeloma and healthy blood cells introduces additional competing labels, so a tissue image can also be assigned to a category represented by a different specimen type. Separating these assignments from errors among lymphoma subtypes clarifies the contribution of each collection to the performance of a multiclass model.

The interpretation of errors across collections becomes more complex when specimen type and acquisition source vary together. Salehi et al.~\cite{salehi} investigated cross-domain feature extraction in three peripheral blood cell datasets acquired under different laboratory conditions. Variations in staining, illumination and microscopy procedures that impede transfer across laboratories may also help distinguish categories associated with particular sources in a pooled dataset. The CLAIM 2024 recommendations emphasize reporting the level at which training and test data are separated~\cite{claim}. Evaluation on held-out images from the contributing collections estimates performance under the acquisition conditions represented in those collections. Determining which features of a particular field influenced the classification requires additional evidence about the spatial distribution of the model response across individual cells and the \mbox{surrounding background.}

Spatial annotations offer a reference for relating that response to cellular structures. In multiple myeloma, Andrade et al.~\cite{andrade} developed a plasma cell identification model using annotated bone marrow aspirate images, while the SegPC-2021 challenge~\cite{gupta} provided separate masks for plasma cell nuclei and cytoplasm. These annotations permit evaluation of localization at the level of individual cellular compartments. The spatial extent of an attribution map also depends on how the explanation method represents the image. Grad-CAM~\cite{cam} weights convolutional feature maps using spatially averaged gradients, whereas Grad-CAM++~\cite{plus} uses spatially varying coefficients to weight positive gradients. LIME~\cite{lime} estimates local contributions by perturbing image segments, and SHAP-BPT~\cite{bpt} estimates contributions over a hierarchy of regions defined by a binary partition tree. Consequently, the measured overlap with a cellular annotation can vary with the resolution of the attribution map and the anatomical boundaries chosen as the reference.

Studies of leukemia imaging have evaluated the spatial localization of attributions alongside the sensitivity of predictions to perturbation. Ashikuzzaman et al.~\cite{ashik} examined prediction confidence, localization accuracy, LIME stability and insertion and deletion scores. For EfficientNet-B1, EfficientNet-B5 and Xception, the reported insertion areas under the curve were 0.78, 0.76 and 0.74, respectively, with corresponding deletion values of 0.18, 0.19 and 0.21. These estimates characterize variation across classifiers. Jammal~\cite{jammal} compared Grad-CAM, integrated gradients, SHAP and LIME on 200 correctly classified images drawn equally from two acute lymphoblastic leukemia datasets. Expert annotations were available for 60 images, for which the reported pointing-game scores of 0.91 for Grad-CAM and 0.84 for SHAP measured how often peak attribution fell within an annotated region. This measure leaves the contributions of the remaining regions unresolved, while restriction to correct predictions limits the comparison to explanations of successful classifications. When each network contributes only its correctly classified images, the resulting samples may also differ in composition. A common sample drawn by reference class permits comparison across networks without excluding the fields on which their predictions diverge.

The distinction between spatial localization and faithfulness is particularly relevant when visually similar maps arise from different models. Adebayo et al.~\cite{sanity} found that some saliency maps remained visually similar after randomization of network parameters, while Arun et al.~\cite{arun} observed differences in saliency maps across architectures with comparable classification performance. Insertion and deletion provide a complementary assessment by measuring changes in the target probability as regions are progressively restored or removed~\cite{rise}. Gomez et al.~\cite{gomez} showed that different attribution magnitudes can yield identical curves when pixel ordering is preserved. Gevaert et al.~\cite{gevaert} further demonstrated that the relative performance of attribution methods varies across metrics and datasets. The interpretation of a ranking consequently depends on the perturbation protocol and the prediction being explained. Insertion measures how rapidly the predicted-class probability recovers as the most highly ranked regions become visible, whereas deletion measures how rapidly it declines when those regions are removed. In a microscopic field containing several similar cells, a single cell may provide sufficient evidence for the prediction even when other cells independently support the same class. Restoring that cell could therefore produce a sharp increase in probability, while its removal from the intact field could have little effect. Comparing attribution methods on the same prediction within each network makes it possible to examine how these complementary responses influence the relative ranking of the methods.

The studies reviewed differ in the unit of prediction, the range of competing diagnoses and the criteria used to evaluate explanations. As a result, reported differences in aggregate accuracy provide limited evidence about the class pairs responsible for variation in performance when smear and tissue images share a common set of labels. In particular, an error involving a common category can account for a small fraction of its reference images yet contribute substantially to false positives in a less prevalent category. The corresponding attribution evidence is also difficult to compare when networks assign different labels to the same field or when evaluation is restricted to correctly classified images. A common test set permits direct comparison of the direction and frequency of errors across networks. Within that set, matching each explanation to the original predicted class preserves the distinction between the category assigned by the classifier and the reference diagnosis. This distinction is particularly important for assessing the faithfulness of explanations in fields for which the two labels differ.
\par\endgroup

\section{Materials and methods}
After duplicate screening of the pooled image collections, stratified sampling allocated 27,806 images to model development and 4,909 to a held-out test set. GoogLeNet, ResNet-50 and EfficientNet-B0 shared the same three cross-validation folds within the development set. Following cross-validation, a new instance of each network was trained on the full development set and evaluated on the held-out images. The resulting predictions provided the basis for class-specific performance estimates and defined the target class for attribution. For each of 25 randomly selected test images per reference category, all four attribution methods explained the same prediction within each network.

\subsection{Image sources and class definitions}
{\linespread{1.035}\selectfont The seven categories corresponded to the reference labels supplied by five public collections (Table~\ref{tab:inventory}). The Raabin leukemia collection provided 7,349 acute and 4,918 chronic leukemia images~\cite{raabin}, while Raabin-WBC contributed 4,162 healthy blood cell images~\cite{wbc}. The Blood Cancer Dataset comprised 5,000 tissue images each of chronic lymphocytic leukemia (CLL), follicular lymphoma and mantle cell lymphoma~\cite{lymph}. The multiple myeloma category combined 1,286 images from SegPC-2021 and LabIA-UFBA~\cite{seg,lab}. The distinction between chronic leukemia and CLL reflected differences in specimen type \mbox{and annotation across collections.}\looseness=1\par}

\onecolumn
\noindent\begin{minipage}[t]{.482\linewidth}
Raabin classified blood smears as acute or chronic leukemia without specifying myeloid or lymphoid lineage, whereas the Blood Cancer Dataset identified CLL in tissue sections. The label \emph{Lymph CLL} distinguished tissue sections from smears.
\end{minipage}\hfill%
\begin{minipage}[t]{.482\linewidth}
This distinction reflected specimen type and did not imply mutually exclusive clinical diagnoses. Figure~\ref{fig:samples} shows a representative image from each of the seven categories, and Figure~\ref{fig:design} outlines the training and evaluation procedure.
\end{minipage}\par\medskip

\noindent\begin{minipage}{\linewidth}
\centering
\begin{minipage}{.86\linewidth}
\centering\sffamily\fontsize{7.5}{9}\selectfont
\includegraphics[width=\linewidth,trim=0bp 117bp 0bp 0bp,clip]{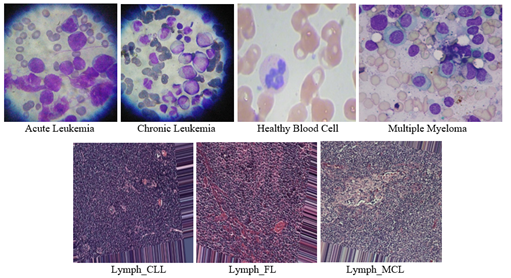}\par
\makebox[.235\linewidth]{Acute leukemia}\makebox[.23\linewidth]{Chronic leukemia}\makebox[.24\linewidth]{Healthy blood cells}\makebox[.295\linewidth]{Multiple myeloma}\par\smallskip
\includegraphics[width=\linewidth,trim=0bp 11bp 0bp 106.5bp,clip]{sample_images.png}\par
\hspace*{.14\linewidth}\makebox[.24\linewidth]{Lymph CLL}\makebox[.24\linewidth]{FL}\makebox[.24\linewidth]{MCL}\hspace*{.14\linewidth}
\end{minipage}\par
\captionof{figure}{Representative microscopic images of the seven reference classes. The lower row shows tissue sections classified as chronic lymphocytic leukemia (Lymph CLL), follicular lymphoma (FL) or mantle cell lymphoma (MCL). Image scales vary.}
\label{fig:samples}
\end{minipage}\par
\medskip
\noindent\begin{minipage}{\linewidth}
\centering\renewcommand{\arraystretch}{1.20}
\captionof{table}{Class distribution before and after training augmentation. Final training counts include one transformed copy of each of the 1,093 multiple myeloma images in the development set.}
\label{tab:inventory}\medskip
\begin{tabular*}{\linewidth}{@{\extracolsep{\fill}}lrrrr@{}}
\toprule
\fontsize{10}{12}\selectfont Class & Source total & Development & Test & Final training\\
\midrule
Acute leukemia &7,349&6,246&1,103&6,246\\
Chronic leukemia &4,918&4,180&738&4,180\\
Healthy blood cells &4,162&3,537&625&3,537\\
Lymph CLL &5,000&4,250&750&4,250\\
Follicular lymphoma &5,000&4,250&750&4,250\\
Mantle cell lymphoma &5,000&4,250&750&4,250\\
Multiple myeloma &1,286&1,093&193&2,186\\
\midrule
Total &32,715&27,806&4,909&28,899\\
\bottomrule
\end{tabular*}
\end{minipage}
\begin{multicols}{2}\raggedcolumns\linespread{1.05}\selectfont\setlength{\parskip}{3pt}
Pooling the collections preserved equal representation of the three tissue categories but yielded a 5.7-fold difference in image counts between acute leukemia and multiple myeloma (Table~\ref{tab:inventory}). Stratification maintained these proportions in the development and test sets. Augmentation increased the number of multiple myeloma images used for final training from 1,093 to 2,186 without altering the 193 test images.

\subsection{Image preprocessing}
Duplicate screening encompassed all five collections after pooling and before partitioning. SHA-256 hashes identified byte-identical files, while perceptual hashing flagged visually similar images as potential near-duplicates. Following screening, stratified random allocation by reference class using \texttt{splitfolders} (seed 42) assigned 27,806 images to development (approximately 85\%) and 4,909 to testing (approximately 15\%). The test set, which included 750 images from each tissue category and 193 multiple myeloma images, remained separate from cross-validation and augmentation. The split was defined at the image level, and separation by patient or slide could not be verified.

A common preprocessing protocol standardized image format, spatial resolution and channel intensities across the three networks. The leukemia and lymphoma collections contained JPEG images, and the SegPC-2021 bitmap images were converted to JPEG using OpenCV. In every partition, preprocessing comprised resizing RGB images to $224\times224$ pixels and scaling intensities to $[0,1]$ before channel-wise normalization. For channel $c$, the standardized intensity was $(u_c-\mu_c)/\sigma_c$, where $u_c$ denotes the scaled intensity and the ImageNet means $\mu=(0.485,0.456,0.406)$ and standard deviations $\sigma=(0.229,0.224,0.225)$ follow RGB order.
\end{multicols}
\noindent\begin{minipage}{\linewidth}

\centering
\includegraphics[width=1\linewidth]{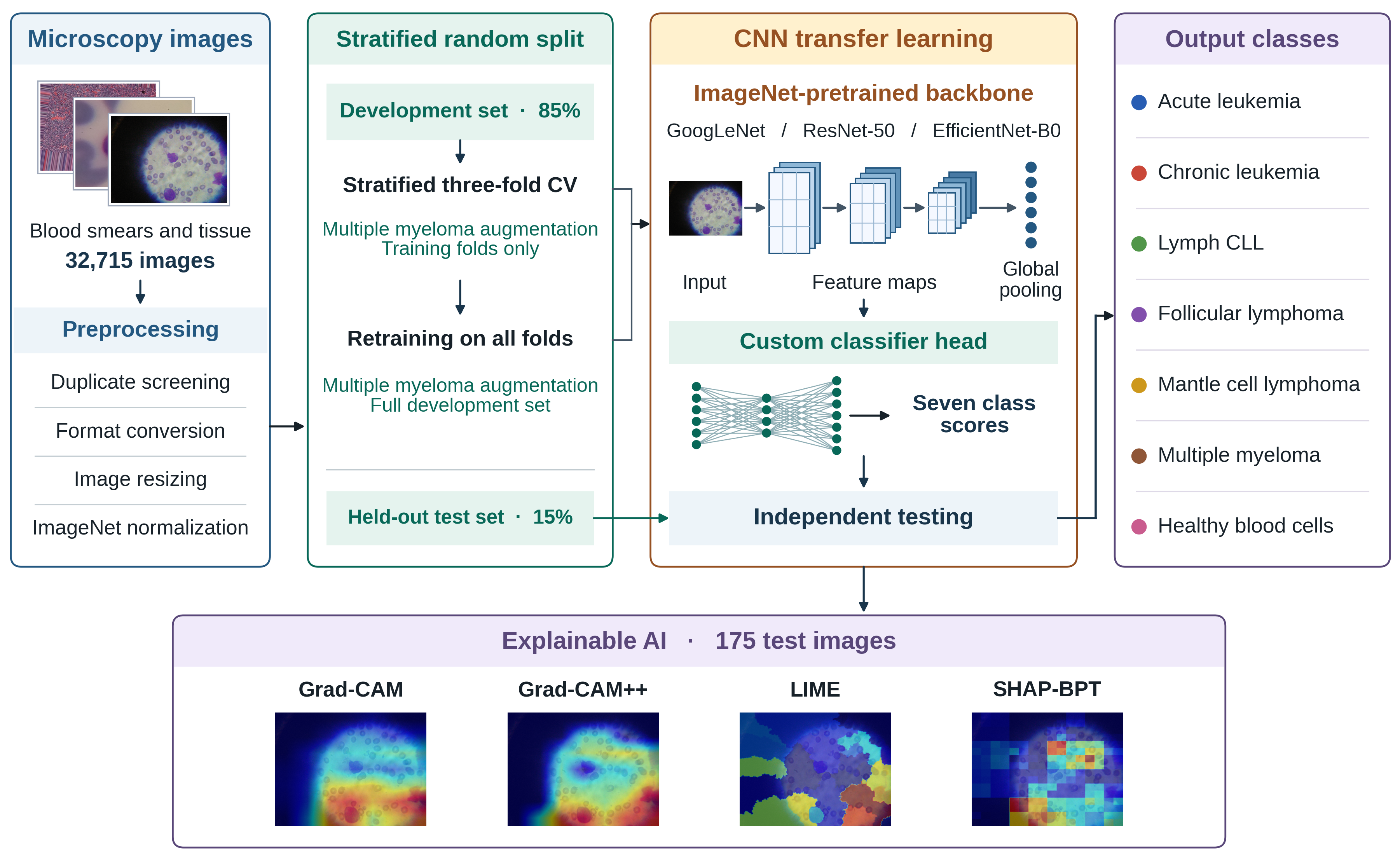}
\captionof{figure}{Study design for seven-class image classification and attribution analysis. After stratified three-fold cross-validation, each network was trained on the full development set and evaluated on the same held-out images. The maps illustrate an EfficientNet-B0 prediction for an acute leukemia image.}
\label{fig:design}
\end{minipage}
\smallskip

\begin{multicols}{2}\linespread{1.12}\selectfont
\subsection{Cross-validation and data augmentation}
\setlength{\parskip}{3pt}

Stratified three-fold cross-validation within the development set maintained comparable class proportions across folds. A single set of partitions generated with \texttt{StratifiedKFold} (seed 42) served all three architectures, ensuring that each network was evaluated on the same validation images in each fold. Each partition served once for validation, with the other two forming the corresponding training set. Augmentation followed fold assignment so that transformed copies of the validation images could not enter the training set for that fold.

Multiple myeloma accounted for 1,093 of the 27,806 development images (3.93\%). To increase its representation by a fixed amount in each training set, every original multiple myeloma image was retained alongside exactly one transformed copy (Figure~\ref{fig:aug}). The transformation applied to each image was selected at random from horizontal or vertical reflection, rotation through $90^\circ$, $180^\circ$ or $270^\circ$, and combinations of reflection and rotation. This procedure doubled the number of multiple myeloma inputs in each training partition without altering the composition of the validation or test sets.

The three validation folds contained 364, 364 and 365 multiple myeloma images, leaving 729, 729 and 728 original images in the respective training partitions. Augmentation increased these counts to 1,458, 1,458 and 1,456. Application of the same rule to the complete development set increased the proportion of multiple myeloma inputs to 7.56\% during final training, while the corresponding proportion in the held-out test set remained at 3.93\% (Table~\ref{tab:inventory}).
\end{multicols}
\noindent\begin{minipage}{\linewidth}
\centering
\begin{minipage}{.74\linewidth}
\centering
\includegraphics[width=\linewidth,trim=0bp 15.5bp 0bp 0bp,clip]{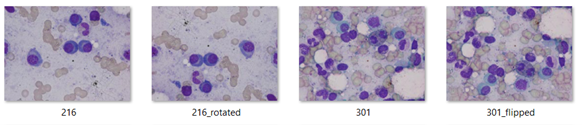}\par
{\sffamily\fontsize{7}{8.5}\selectfont
\makebox[.25\linewidth]{\textbf{(a)} Original image}%
\makebox[.25\linewidth]{\textbf{(b)} 180\textdegree{} rotation}%
\makebox[.25\linewidth]{\textbf{(c)} Original image}%
\makebox[.25\linewidth]{\textbf{(d)} Vertical flip}\par}
\end{minipage}\par
\captionof{figure}{Examples of multiple myeloma augmentation in the training set. A $180^\circ$ rotation of (a) produced (b), and vertical reflection of (c) produced (d). Each training image in this class contributed one augmented copy.}
\label{fig:aug}
\end{minipage}

\begin{multicols}{2}\raggedcolumns\linespread{1.04}\selectfont
\setlength{\parskip}{2pt}
\subsection{Network architecture and fine-tuning}
Within each training partition, the same seven-class prediction task was used to fine-tune three ImageNet-pretrained convolutional networks. Global average pooling converted the final feature maps of each backbone into a feature vector whose dimension depended on the architecture. Despite differences in input dimensionality, each classification head comprised two fully connected hidden layers of 512 and 256 units, respectively, and a seven-unit output layer. Batch normalization, rectified linear unit (ReLU) activation and 30\% dropout were applied in each hidden layer. A linear projection of the second hidden representation produced one logit per class.

Partial fine-tuning jointly optimized the classification head and the terminal stages of each backbone while keeping earlier parameters fixed. In GoogLeNet~\cite{google}, the trainable backbone comprised Inception modules 5a and 5b, which supplied 1,024 features after pooling. ResNet-50~\cite{res} used \texttt{IMAGENET1K\_V2} weights and restricted backbone optimization to the final residual stage (\texttt{layer4}), yielding 2,048 pooled features. In EfficientNet-B0~\cite{eff}, optimization extended from the final mobile inverted bottleneck (MBConv) stage through the subsequent convolutional layer, yielding 1,280 pooled features. The trainable layers specified for each architecture remained unchanged across folds and during final training.

\setlength{\parskip}{2pt}
\setlength{\abovedisplayskip}{8pt}
\setlength{\belowdisplayskip}{8pt}
\subsection{Model training and validation protocol}
Each fold began with a separately initialized instance of each network. Training used PyTorch with CUDA acceleration on an NVIDIA GPU and proceeded for ten epochs with a batch size of 64. The Adam optimizer~\cite{adam} minimized categorical cross-entropy at a learning rate of $10^{-3}$. For an image $x$ with reference label $y$, the loss was $-\log f_y(x)$, where $f_y(x)$ denotes the softmax probability assigned to class $y$.

Training and validation loss and accuracy were recorded at every epoch, with validation performed in evaluation mode under fixed parameters. To compare networks at a common training duration, the prespecified endpoint for fold $f$ was the validation accuracy $a_f$ at epoch 10, irrespective of when accuracy peaked. The mean and sample standard deviation across folds were calculated as
\begin{equation}
\bar a=\frac{1}{3}\sum_{f=1}^{3}a_f,\qquad
s_a=\sqrt{\frac{1}{2}\sum_{f=1}^{3}(a_f-\bar a)^2}.
\end{equation}
Because training partitions overlapped, $s_a$ describes variation across folds and does not estimate uncertainty in held-out test performance. For the held-out evaluation, each network was reinitialized with ImageNet weights after cross-validation and trained on the entire development set under the same optimization schedule. The addition of 1,093 transformed multiple myeloma images yielded 2,186 inputs for this category and 28,899 training inputs overall. These three final models generated all predictions for the held-out test set.

\subsection{Classification metrics and error analysis}
For each final model, the class with the highest softmax probability defined the predicted label. The resulting confusion matrix $C$ contained the number $C_{ij}$ of images with reference label $i$ and predicted label $j$. For class $k$, the diagonal entry $d_k=C_{kk}$ counted correct predictions, while the row and column totals $r_k=\sum_j C_{kj}$ and $q_k=\sum_i C_{ik}$ counted reference and predicted instances, respectively. Overall accuracy was $\sum_k d_k/4{,}909$, and the corresponding class-specific metrics were
\begin{equation}
 P_k=\frac{d_k}{q_k},\qquad R_k=\frac{d_k}{r_k},\qquad
 F_{1,k}=\frac{2d_k}{r_k+q_k}.
\end{equation}
To give each of the $K=7$ categories equal weight regardless of frequency, precision, recall and F1 were averaged separately across classes. For $m\in\{P,R,F_1\}$, the macro average was
\begin{equation}
 m_{\mathrm{macro}}=\frac{1}{K}\sum_{k=1}^{K}m_k.
\end{equation}

All calculations used the original counts before rounding or conversion to percentages. The off-diagonal entries retained the direction of each error, while $C_{ij}+C_{ji}$ quantified total confusion between classes $i$ and $j$. The observed errors comprised four mutually exclusive groups covering acute versus chronic leukemia, confusion among lymphoma subtypes, errors involving multiple myeloma, and healthy blood cells versus either leukemia category. For the 2,250 tissue images, separate counts distinguished confusion among lymphoma labels from assignments to other categories.

\subsection{Image sampling and attribution targets}
\setlength{\parskip}{4pt}
Whereas the confusion matrices retained the observed test frequencies, the attribution analysis assigned equal weight to each category through stratified random sampling of 25 test images per reference class. Applying four attribution methods to the same 175 images across three classifiers yielded 2,100 maps for 525 image--classifier pairs. Within each pair, the original prediction determined the target for all four explanations, including cases in which the prediction differed from the reference label.

For an unperturbed image $x$, the logit $z_j(x)$ and softmax probability $f_j(x)$ corresponded to class $j$. The target $c=\arg\max_j f_j(x)$ remained fixed throughout the analysis of that prediction. Consequently, classifiers assigning different labels to the same image had different explanation targets. All networks operated in evaluation mode with fixed parameters.

\subsection{Visual attribution methods}
For each image and target class $c$, the four methods estimated spatial contributions at different spatial scales (Figure~\ref{fig:attrib}). Grad-CAM and Grad-CAM++ used gradients at the final convolutional layer, whereas LIME and SHAP-BPT estimated contributions from the response of the classifier to regional perturbations.

For Grad-CAM~\cite{cam}, the gradient of the target logit $z_c$ with respect to feature map $A^k$ was averaged over its $Z$ spatial locations to obtain the channel weight $w_k^c$. The resulting channel weights and the attribution map $L^c$ were defined as
\begin{equation}
w_k^c=\frac{1}{Z}\sum_{i,j}\frac{\partial z_c}{\partial A^k_{ij}},
\qquad L^c=\operatorname{ReLU}\left(\sum_k w_k^c A^k\right).
\end{equation}
Grad-CAM++~\cite{plus} used spatially varying coefficients to weight positive gradients at the same layer. Resizing the resulting maps to $224\times224$ pixels aligned the spatial coordinates of each map with those of the input image.

For local interpretable model-agnostic explanations (LIME)~\cite{lime}, binary indicators encoded the presence of individual superpixels. Each explanation used 1,000 sampled configurations in which masked superpixels received an RGB value of zero before normalization. A local ridge regression related the target probabilities for these configurations to the superpixel indicators, with proximity weights derived from the cosine distance to the unmasked configuration. The sign of each coefficient indicated whether the corresponding superpixel contributed positively or negatively to the target probability in the local model.

SHAP-BPT organized image regions into a binary partition tree~\cite{bpt} initialized by simple linear iterative clustering (SLIC)~\cite{slic} in CIELAB color space. Segmentation targeted 144 superpixels with a compactness parameter of 8 and Gaussian smoothing at $\sigma=1$. A Gaussian-blurred copy of the input provided the replacement values for masked regions. Changes in target probability as regions were included or excluded according to the tree yielded estimates of their hierarchical contributions (Owen values), with a maximum of 1,024 model evaluations per explanation in batches of 32.

Visual comparison of the four maps for each image--classifier pair focused on the location and extent of highlighted regions relative to visible cells and field boundaries (Figure~\ref{fig:maps}). Map-specific color scales precluded direct comparisons of attribution magnitude, and the evaluation subset lacked expert spatial annotations for measuring overlap with cellular boundaries.

\end{multicols}

\noindent\begin{minipage}{\linewidth}
\centering
\includegraphics[width=.78\linewidth]{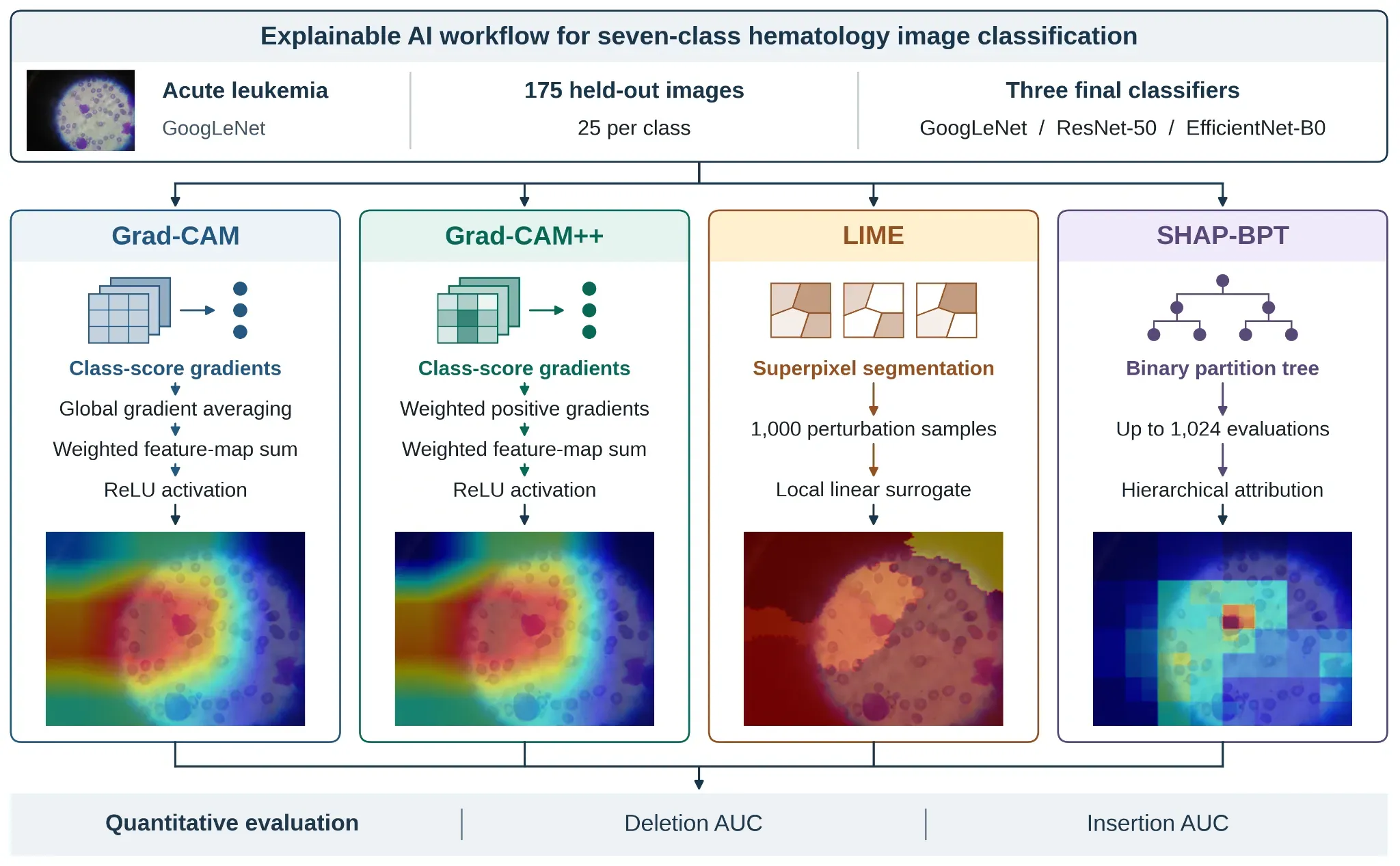}
\captionof{figure}{Attribution analysis of 175 held-out images. The four maps explain the same GoogLeNet prediction for an acute leukemia image. LIME used 1,000 perturbations and SHAP-BPT used up to 1,024 model evaluations per explanation.}
\label{fig:attrib}
\end{minipage}\par\medskip
\begin{multicols}{2}\linespread{1.04}\selectfont\setlength{\parskip}{4pt}
\setlength{\parskip}{4pt}
\linespread{1.10}\selectfont
\setlength{\abovedisplayskip}{8pt}
\setlength{\belowdisplayskip}{8pt}
\subsection{Evaluation of attribution faithfulness}\par
The quantitative analysis assessed the dependence of each prediction on the regions prioritized by the attribution methods. Insertion and deletion curves~\cite{rise} tracked the probability assigned to the original target class as progressively larger fractions of the image were restored or masked. For each image, the four methods shared a common perturbation schedule and a common baseline within each test. These baselines were specified independently of the masking procedures used to generate LIME and SHAP-BPT explanations.

At each of 101 steps from $p=0$ to $p=1$ in increments of 0.01, the binary mask $M_p$ selected the highest-ranked fraction $p$ of image locations. With $B_\mu$ denoting the mean-value replacement image and $B_G$ the Gaussian-blurred input, the deletion and insertion procedures generated the respective inputs
\begin{align}
 x_{\mathrm{del}}(p)&=(1-M_p)\odot x+M_p\odot B_\mu,\\
 x_{\mathrm{ins}}(p)&=M_p\odot x+(1-M_p)\odot B_G,
\end{align}
where $\odot$ denotes element-wise multiplication. Deletion progressively replaced the selected pixels in the original image with mean values, while insertion restored their original values in the blurred image following the same ranking.

At each step, the response $f_c(x_t(p))$ for $t\in\{\mathrm{del},\mathrm{ins}\}$ referred to the original target class even when perturbation changed the most probable class. Integration over the perturbed fraction yielded one area under the curve (AUC) per image. For each classifier and attribution method, the mean across the 175 images was
\begin{equation}
 \overline{\mathrm{AUC}}_t =
 \frac{1}{175}\sum_{i=1}^{175}\int_0^1 f_{c_i}\bigl(x_{i,t}(p)\bigr)\,\mathrm{d}p ,
\end{equation}
where $c_i$ denotes the original predicted class for image $i$. A higher insertion AUC indicates greater average recovery of the target probability during restoration, whereas a lower deletion AUC indicates a lower average probability as the prioritized regions are removed.

Accordingly, the four methods were ranked within each classifier by decreasing mean insertion AUC and increasing mean deletion AUC. The comparison assessed agreement at the highest rank and across all six method pairs. A pair was concordant when the method with the higher mean insertion AUC also had the lower mean deletion AUC. This definition measures agreement between rankings of the aggregate scores and does not quantify the frequency of agreement on \mbox{individual images.}\parfillskip=0pt plus .75\linewidth\looseness=1\par
\end{multicols}

\begin{multicols}{2}\linespread{1.08}\selectfont\setlength{\parskip}{1pt}
\section{Results}
Across the three networks, the number of misclassified images ranged from 65 to 165 among the 4,909 held-out images, with macro F1 scores ranging from 95.84\% to 98.49\%. On the class-balanced subset of 175 images, insertion and deletion identified the same highest-ranked attribution method for two of the three networks.

\subsection{Cross-validation performance}
At epoch ten, mean validation accuracy across the three folds was $98.16\pm0.48$\% for ResNet-50, $97.62\pm0.48$\% for GoogLeNet and $97.11\pm0.81$\% for EfficientNet-B0 (Table~\ref{tab:fold}). In the first fold, GoogLeNet exceeded ResNet-50 by 0.36 percentage points. This ordering reversed in the second and third folds, in which ResNet-50 exceeded GoogLeNet by 0.42 and 1.55 percentage points, respectively. The range across folds was greatest for EfficientNet-B0 (1.60 percentage points), compared with 0.96 for GoogLeNet and 0.95 for ResNet-50.

Training loss decreased over the ten epochs for all three networks, although the validation trajectories differed across folds (Figure~\ref{fig:curves}). In the third fold of GoogLeNet, a transient increase in validation loss at the eighth epoch coincided with a decline in accuracy. For ResNet-50 and EfficientNet-B0, validation accuracy declined from the ninth to the tenth epoch in every fold. Consequently, the final accuracies for these two networks fell below their respective peaks in all three folds.
\end{multicols}\medskip
\par\noindent\begin{minipage}{\linewidth}
\centering
\captionof{table}{Validation accuracy (\%) at the end of epoch 10 for each cross-validation fold. The final column reports the mean $\pm$ sample standard deviation across folds.}
\label{tab:fold}\medskip\renewcommand{\arraystretch}{1.20}
\fontsize{10}{12.5}\selectfont \begin{tabular*}{\linewidth}{@{\extracolsep{\fill}}lrrrr@{}}
\toprule
Model & Fold 1 & Fold 2 & Fold 3 & Mean $\pm$ SD\\
\midrule
GoogLeNet &98.06&97.70&97.10&$97.62\pm0.48$\\
ResNet-50 &97.70&98.12&98.65&$98.16\pm0.48$\\
EfficientNet-B0 &97.97&96.37&96.98&$97.11\pm0.81$\\
\bottomrule
\end{tabular*}
\end{minipage}\par

\medskip
\begin{multicols}{2}\linespread{1.08}\selectfont\setlength{\parskip}{4pt}
\subsection{Multiclass test performance}
The three classifiers retained their cross-validation ranking on the 4,909 held-out images (Table~\ref{tab:test}). ResNet-50 correctly classified 4,844 images (98.68\%), making 74 fewer errors than GoogLeNet (97.17\%) and 100 fewer than EfficientNet-B0 (96.64\%). The advantage persisted when each category contributed equally to the performance estimate. ResNet-50 achieved a macro F1 score of 98.49\%, exceeding GoogLeNet and EfficientNet-B0 by 1.90 and 2.65 percentage points, respectively. The same ordering held for macro precision and recall. Macro recall exceeded macro precision by 0.52 percentage points for ResNet-50, 1.21 for GoogLeNet and 1.24 for EfficientNet-B0.
\end{multicols}\medskip
\par\noindent\begin{minipage}{\linewidth}
\centering
\captionof{table}{Seven-class classification performance on 4,909 held-out images. Accuracy is the percentage of correctly classified images. Precision, recall and F1 are unweighted averages of the seven class-specific percentages.}
\label{tab:test}\medskip\renewcommand{\arraystretch}{1.20}
\begin{tabular*}{\linewidth}{@{\extracolsep{\fill}}lrrrrrr@{}}
\toprule
& & & &\multicolumn{3}{c}{Macro average (\%)}\\
\cmidrule{5-7}
Model & Correct & Errors & Accuracy (\%) & Precision & Recall & F1\\
\midrule
GoogLeNet &4,770&139&97.17&96.03&97.24&96.59\\
ResNet-50 &4,844&65&98.68&98.24&98.76&98.49\\
EfficientNet-B0 &4,744&165&96.64&95.27&96.51&95.84\\
\bottomrule
\end{tabular*}
\end{minipage}\par

\par
\noindent\begin{minipage}{\linewidth}
\centering
\textbf{(a) GoogLeNet}\par
\includegraphics[width=.945\linewidth]{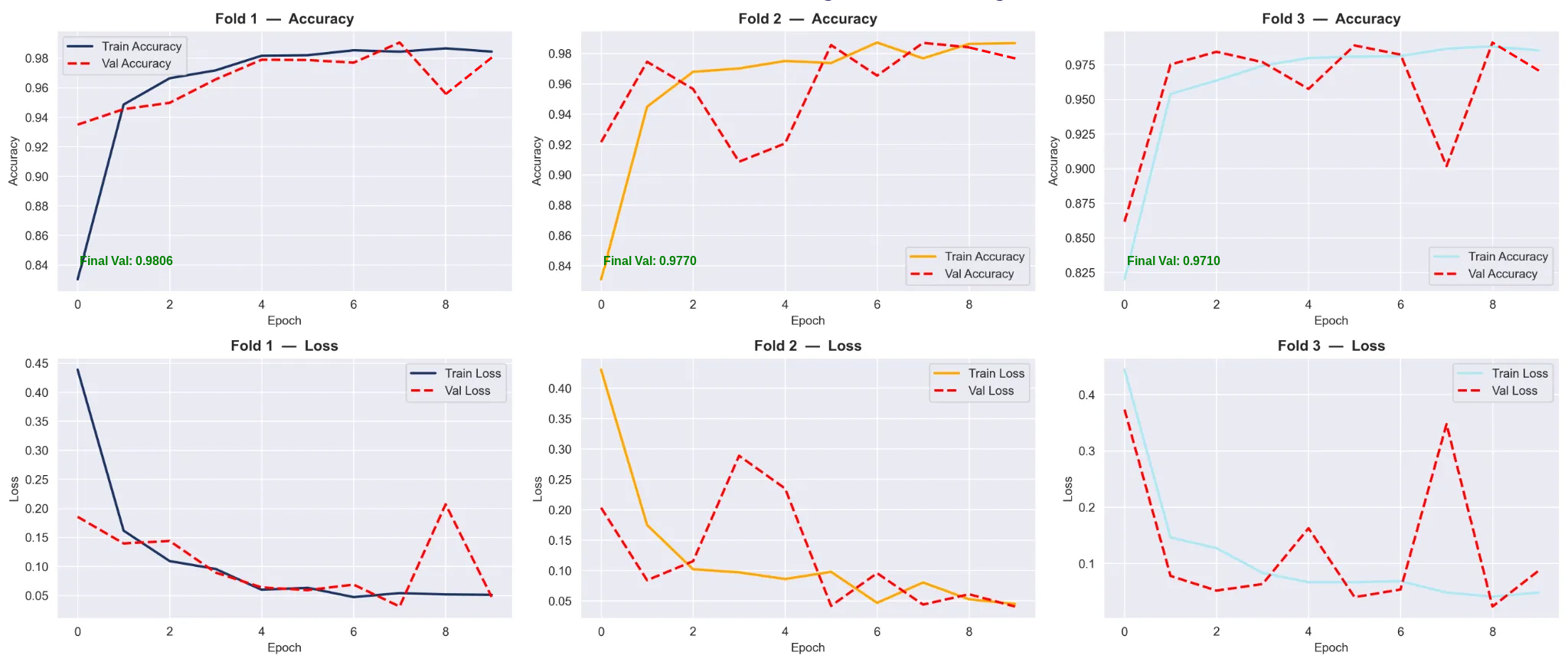}\par
\medskip
\textbf{(b) ResNet-50}\par
\includegraphics[width=.945\linewidth]{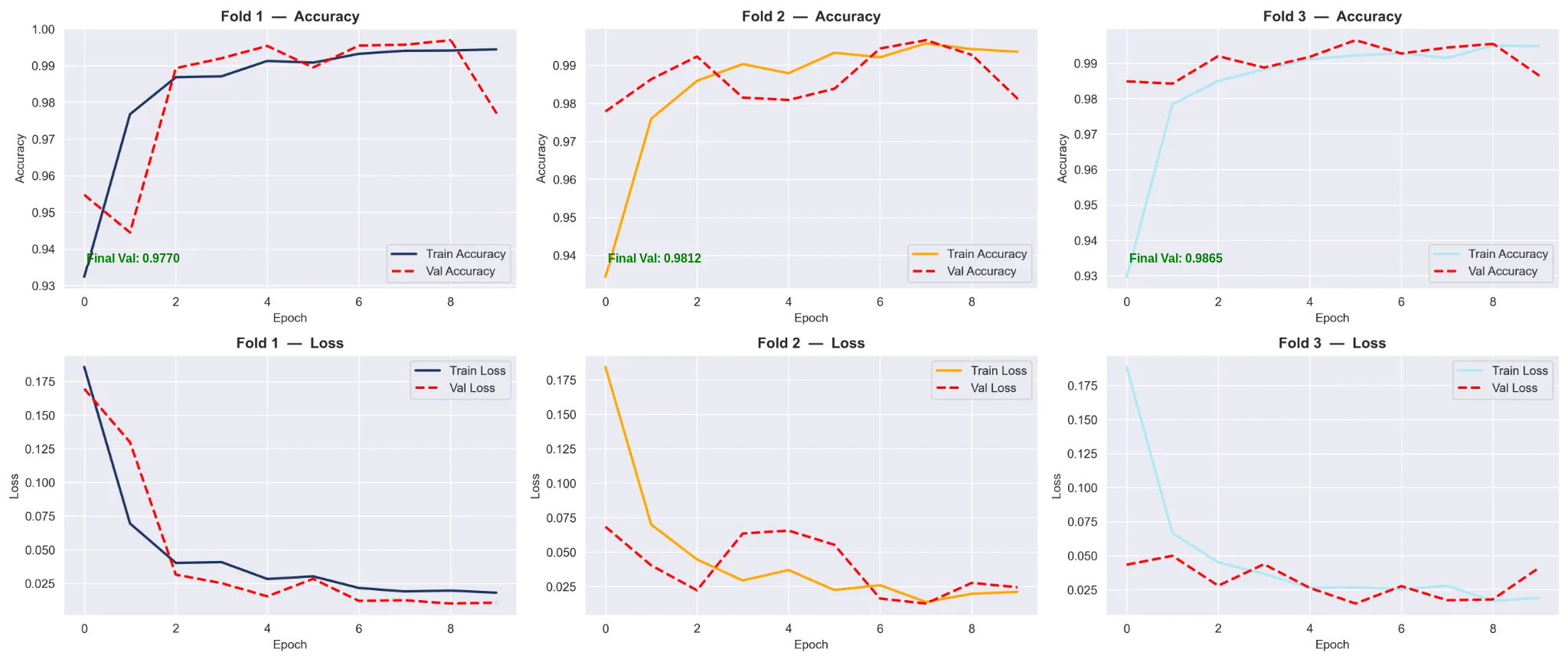}\par
\medskip
\textbf{(c) EfficientNet-B0}\par
\includegraphics[width=.945\linewidth]{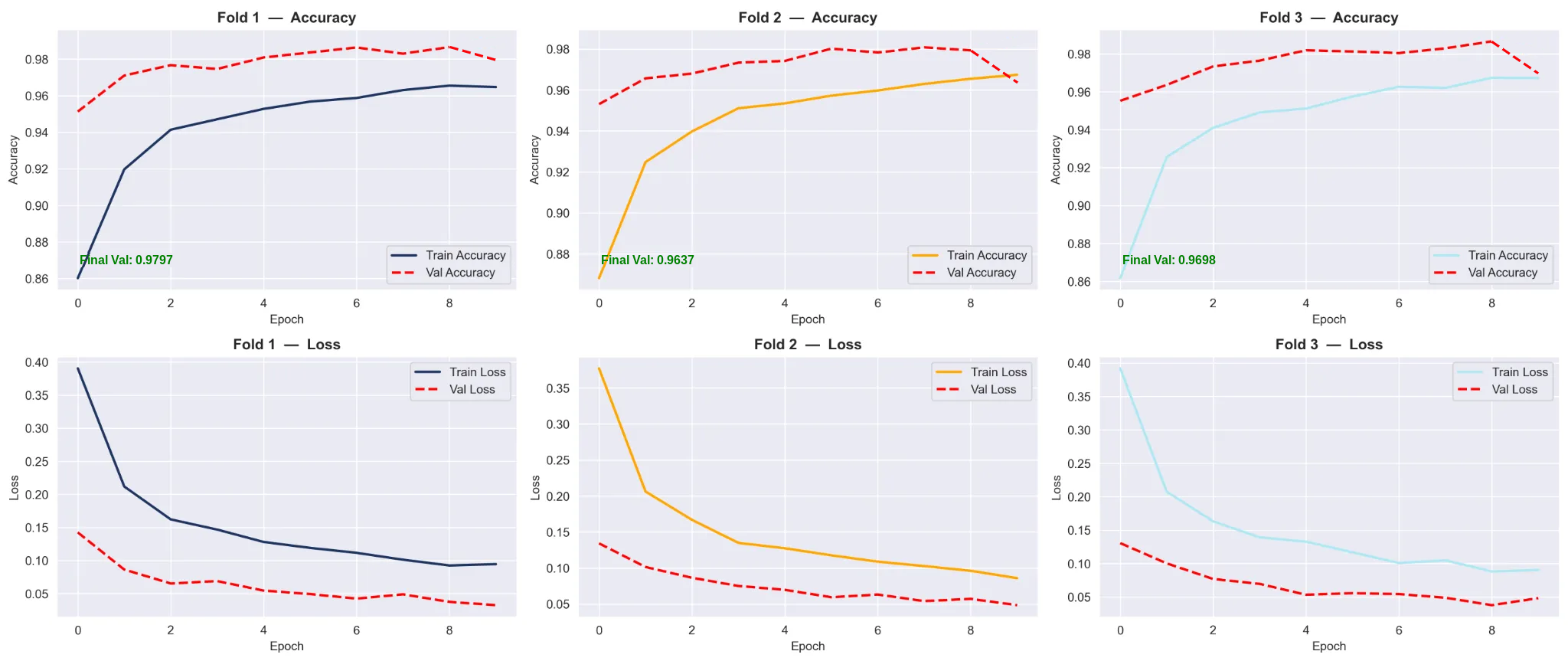}
\par\smallskip
\captionof{figure}{Learning curves for (a) GoogLeNet, (b) ResNet-50 and (c) EfficientNet-B0 across three validation folds. Each column shows accuracy (top) and loss (bottom) for one fold. Solid and dashed lines denote training and validation, respectively. Epochs are indexed from 0 to 9. Vertical scales vary by plot.}
\label{fig:curves}
\end{minipage}\par

\begin{multicols}{2}\linespread{1.08}\selectfont\setlength{\parskip}{4pt}
\subsection{Class-specific performance}
ResNet-50 achieved the highest F1 score in each of the seven classes (Table~\ref{tab:class}). The largest difference occurred in multiple myeloma, where F1 ranged from 88.56\% for EfficientNet-B0 to 96.46\% for ResNet-50. All three networks identified at least 94\% of the 193 myeloma images, but precision ranged from 83.49\% to 94.09\%. ResNet-50 produced 12 false positives, compared with 30 for GoogLeNet and 36 for EfficientNet-B0.

Chronic leukemia was the only category in which ResNet-50 had the lowest recall. It correctly classified 713 of 738 images, compared with 716 for GoogLeNet and 719 for EfficientNet-B0. Fewer false positives (22 versus 43 and 38, respectively) increased its precision to 97.01\%, offsetting the lower recall in the F1 score. Three of these false positives were healthy blood cell images. Conversely, all 622 images that ResNet-50 classified as healthy carried that reference label. Its highest recall occurred in mantle cell lymphoma, with 749 of 750 images correctly classified.
\end{multicols}\medskip
\noindent\begin{minipage}{\linewidth}\centering
\captionof{table}{Class-specific precision (P), recall (R) and F1 score (\%) on the held-out test set. Image counts correspond to the reference labels.}\label{tab:class}\medskip
\setlength{\tabcolsep}{2pt}\renewcommand{\arraystretch}{1.20}
\begin{tabular*}{\linewidth}{@{\extracolsep{\fill}}lrrrrrrrrrr@{}}
\toprule
&&\multicolumn{3}{c}{GoogLeNet}&\multicolumn{3}{c}{ResNet-50}&\multicolumn{3}{c}{EfficientNet-B0}\\
\cmidrule(lr){3-5}\cmidrule(lr){6-8}\cmidrule(lr){9-11}
Class & Images & P&R&F1&P&R&F1&P&R&F1\\
\midrule
Acute leukemia&1,103&98.23&95.83&97.02&98.45&98.10&98.27&98.04&95.38&96.69\\
Chronic leukemia&738&94.33&97.02&95.66&97.01&96.61&96.81&94.98&97.43&96.19\\
Healthy blood cells&625&98.55&97.76&98.15&100.00&99.52&99.76&98.55&98.08&98.32\\
Lymph CLL&750&98.13&97.73&97.93&99.20&99.07&99.13&98.25&97.20&97.72\\
Follicular lymphoma&750&98.25&97.47&97.86&99.33&99.20&99.27&97.05&96.53&96.79\\
Mantle cell lymphoma&750&98.53&98.00&98.26&99.60&99.87&99.73&96.54&96.67&96.60\\
Multiple myeloma&193&86.18&96.89&91.22&94.09&98.96&96.46&83.49&94.30&88.56\\
\bottomrule
\end{tabular*}
\end{minipage}
\par
\begin{multicols}{2}\linespread{1.08}\selectfont\setlength{\parskip}{4pt}
\setlength{\parskip}{3pt}\raggedcolumns Of the 22 images that ResNet-50 incorrectly classified as chronic leukemia, 19 belonged to the acute leukemia category (Figure~\ref{fig:cm}). In the reverse direction, ResNet-50 assigned 15 chronic leukemia images to acute leukemia. The corresponding counts were 31 and 11 for GoogLeNet and 29 and 9 for EfficientNet-B0. Acute and chronic leukemia formed the most frequently confused pair across all three networks, accounting for 34 of 65 errors (52.31\%) for ResNet-50, 42 of 139 (30.22\%) for GoogLeNet and 38 of 165 (23.03\%) for EfficientNet-B0.

The largest contribution to the difference in total errors came from the 2,250 lymphoma images. ResNet-50 misclassified 14, compared with 51 for GoogLeNet and 72 for EfficientNet-B0. These differences accounted for 50\% (37 of 74) and 58\% (58 of 100) of the respective reductions in total errors. All 14 ResNet-50 errors involved another lymphoma category. Of the 61 errors within the lymphoma group for EfficientNet-B0, 27 involved confusion between follicular and mantle cell lymphoma. Assignments of lymphoma images to multiple myeloma accounted for 13 of 30 false-positive myeloma predictions by GoogLeNet and 11 of 36 by EfficientNet-B0. All 12 false positives for ResNet-50 originated from leukemia images, ten chronic and two acute.
\par\vspace{-8pt}\subsection{Attribution faithfulness}
The four attribution methods were compared on the same 175 test images using the original prediction of each classifier as the target (Table~\ref{tab:xai}). SHAP-BPT achieved the lowest mean deletion AUC for all three networks. It also achieved the highest mean insertion AUC for GoogLeNet (0.8857) and ResNet-50 (0.8355), exceeding the next highest method, Grad-CAM, by 0.0509 and 0.0237, respectively. For EfficientNet-B0, Grad-CAM ranked first for insertion (0.8688 versus 0.8425 for SHAP-BPT), whereas SHAP-BPT ranked first for deletion (0.7280 versus 0.7363 for Grad-CAM). The AUC differences were 0.0263 for insertion and \mbox{0.0083 for deletion.}
\end{multicols}\medskip
\par\noindent\begin{minipage}{\linewidth}
\centering
\captionof{table}{Mean area under the insertion and deletion curves for 175 test images (25 per class). Bold values identify the highest insertion AUC and lowest deletion AUC for each classifier.}
\label{tab:xai}\medskip
\renewcommand{\arraystretch}{1.20}\setlength{\tabcolsep}{2pt}
\begin{tabular*}{\linewidth}{@{\extracolsep{\fill}}lrrrrrr@{}}
\toprule
&\multicolumn{2}{c}{GoogLeNet}&\multicolumn{2}{c}{ResNet-50}&\multicolumn{2}{c}{EfficientNet-B0}\\
\cmidrule(lr){2-3}\cmidrule(lr){4-5}\cmidrule(lr){6-7}
Method & Insertion & Deletion & Insertion & Deletion & Insertion & Deletion\\
\midrule
Grad-CAM & 0.8348 & 0.7616 & 0.8118 & 0.6159 & \textbf{0.8688} & 0.7363\\
Grad-CAM++ & 0.8322 & 0.7556 & 0.8117 & 0.6246 & 0.8422 & 0.7529\\
LIME & 0.8018 & 0.8131 & 0.7979 & 0.6729 & 0.8374 & 0.7614\\
SHAP-BPT & \textbf{0.8857} & \textbf{0.7407} & \textbf{0.8355} & \textbf{0.5786} & 0.8425 & \textbf{0.7280}\\
\bottomrule
\end{tabular*}
\end{minipage}\par

\par\medskip
\par\medskip\noindent\begin{minipage}{\linewidth}\centering
\begin{minipage}{.49\linewidth}\centering
\textbf{(a) GoogLeNet}\par\includegraphics[width=\linewidth]{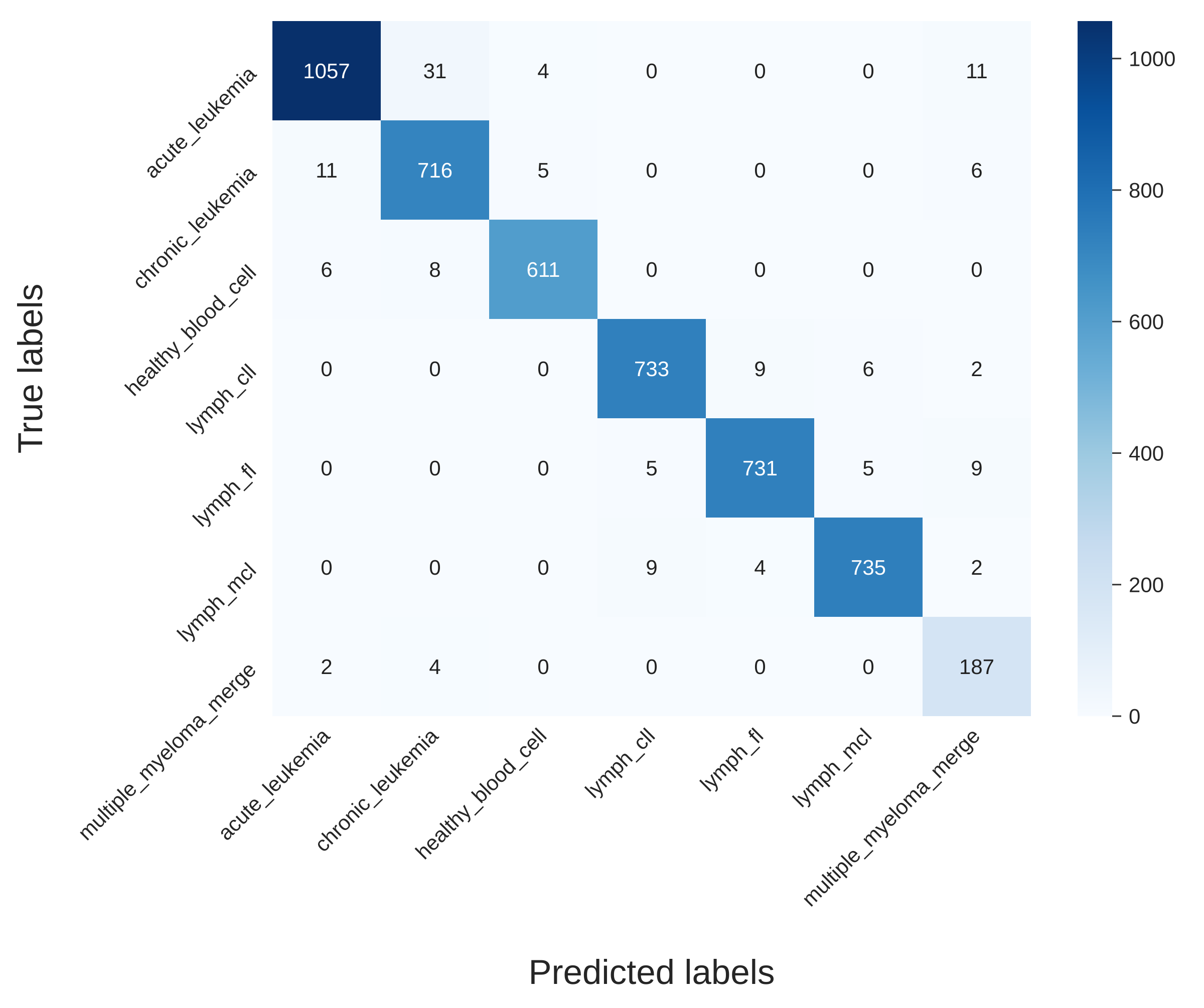}
\end{minipage}\hfill%
\begin{minipage}{.49\linewidth}\centering
\textbf{(b) ResNet-50}\par\includegraphics[width=\linewidth]{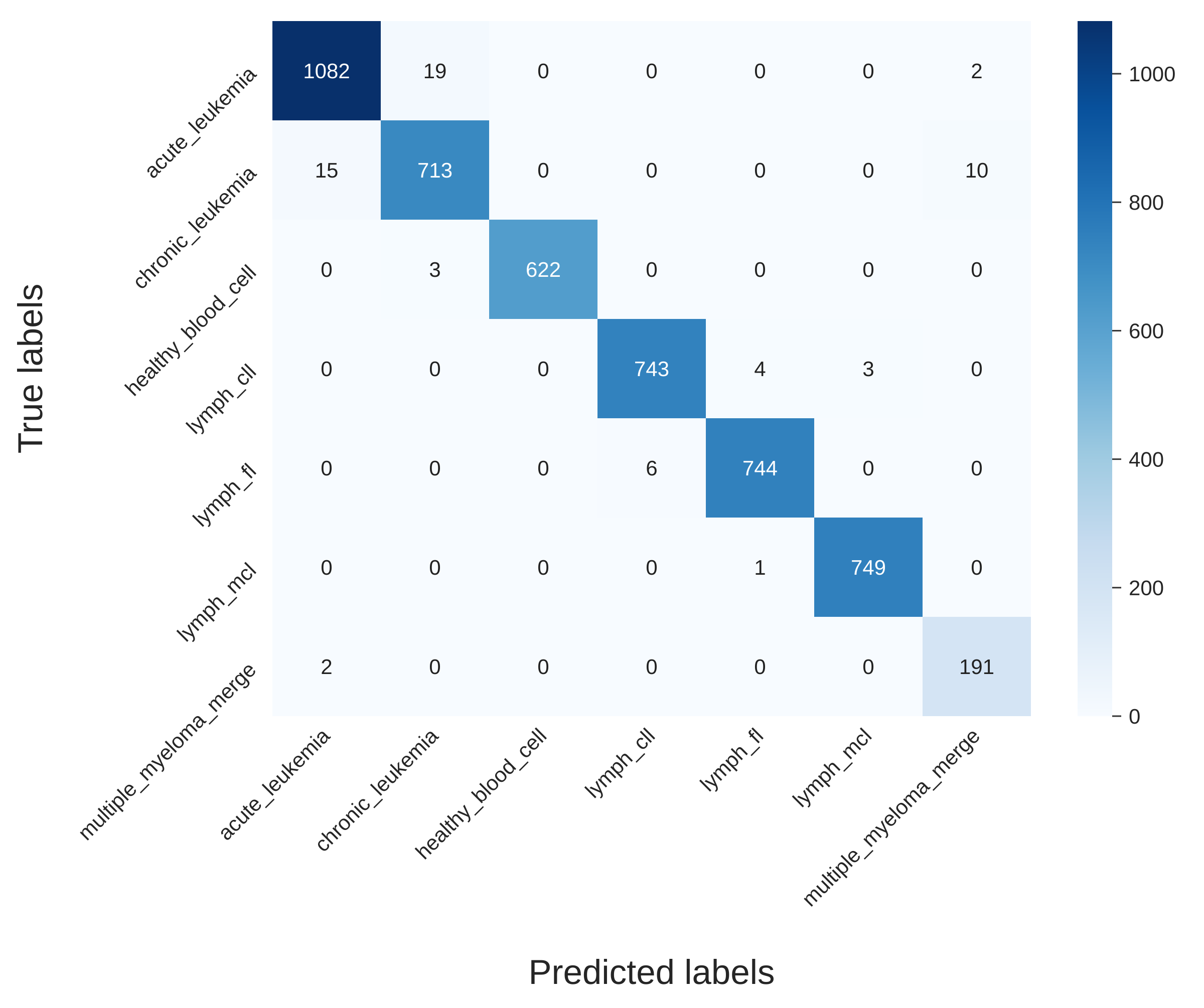}
\end{minipage}\par
\medskip
\begin{minipage}{.49\linewidth}\centering
\textbf{(c) EfficientNet-B0}\par
\includegraphics[width=\linewidth]{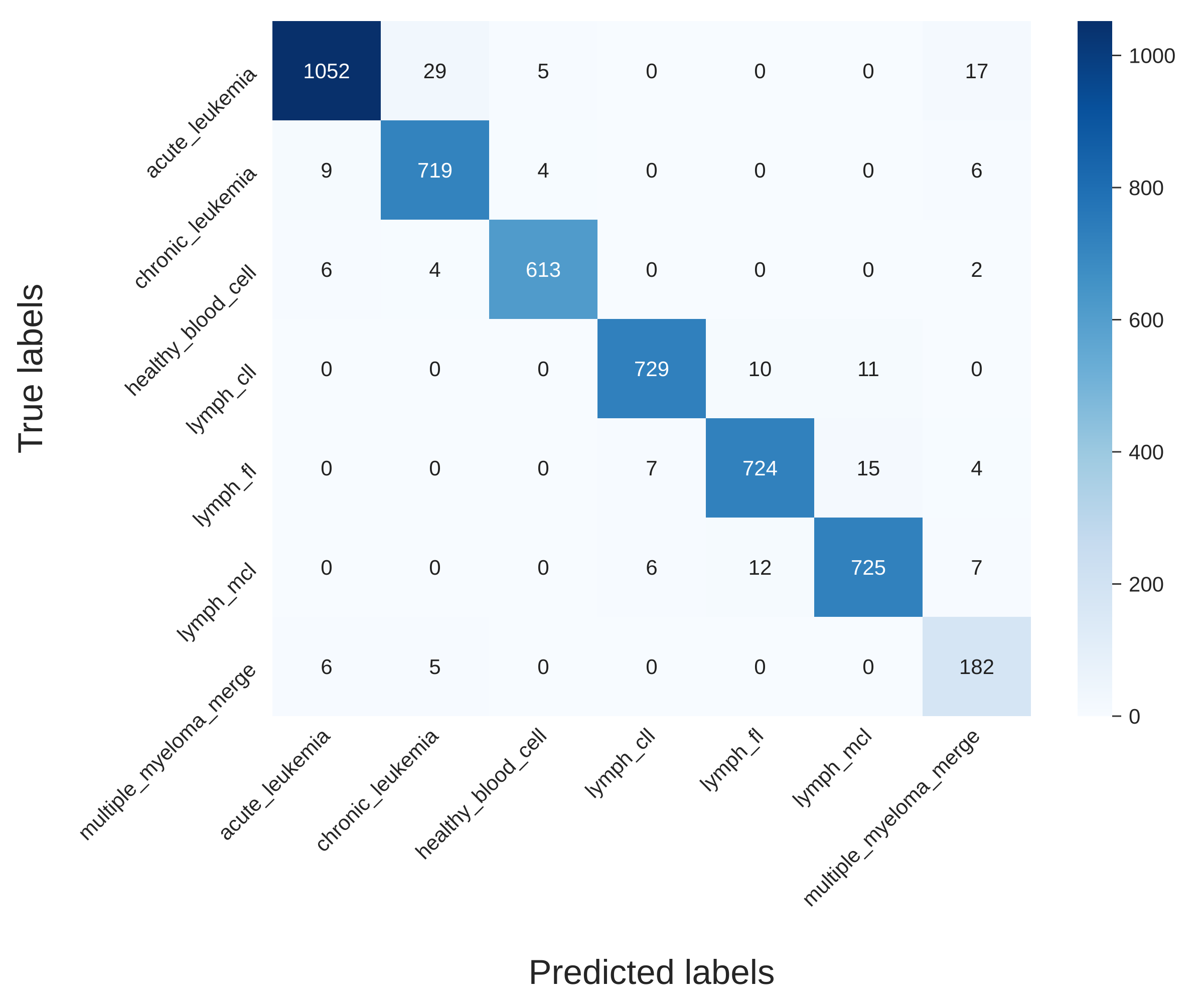}
\end{minipage}\hfill%
\begin{minipage}{.49\linewidth}\centering
\textbf{(d) Errors by category}\par\bigskip
\small\setlength{\tabcolsep}{2pt}\renewcommand{\arraystretch}{1.20}
\begin{tabular*}{\linewidth}{@{\extracolsep{\fill}}lrrr@{}}
\toprule
Error category & (a)&(b)&(c)\\\midrule
Acute and chronic leukemia &42&34&38\\
Within lymphoma labels &38&14&61\\
Myeloma and any other class &36&14&47\\
Healthy cells and leukemia &23&3&19\\
\midrule
Total errors &139&65&165\\\bottomrule
\end{tabular*}
\end{minipage}
\par\smallskip
\captionof{figure}{Confusion matrices for (a) GoogLeNet, (b) ResNet-50 and (c) EfficientNet-B0 on 4,909 test images. Rows and columns represent reference and predicted classes, respectively. Panel (d) sums misclassifications in either direction for each error category. The label \texttt{multiple\_myeloma\_merge} denotes the pooled multiple myeloma class.}\label{fig:cm}
\end{minipage}\par\medskip
\begin{multicols}{2}\linespread{1.08}\selectfont\setlength{\parskip}{4pt}
Insertion and deletion yielded concordant rankings for all six method pairs with ResNet-50 and five of six with each of the other networks (Table~\ref{tab:ranks}). For GoogLeNet, the sole reversal involved Grad-CAM and Grad-CAM++, which exchanged second and third positions. LIME ranked fourth under each criterion for all three networks. Some adjacent ranks corresponded to small differences in mean insertion AUC. Grad-CAM and Grad-CAM++ differed by 0.0001 for ResNet-50, while SHAP-BPT and Grad-CAM++ differed by 0.0003 for EfficientNet-B0. These rankings reflect differences between the means across 175 images. They do not indicate how frequently one method outperformed another on individual images. The two criteria agreed in 16 of 18 pairwise comparisons overall.
\end{multicols}\medskip
\par\noindent\begin{minipage}{\linewidth}
\centering
\captionof{table}{Agreement between insertion and deletion rankings for the six pairs of attribution methods. Concordant pairs retain the same relative order under each criterion.}
\label{tab:ranks}\medskip
\renewcommand{\arraystretch}{1.20}
\begin{tabular*}{\linewidth}{@{\extracolsep{\fill}}lcll@{}}
\toprule
Classifier & Concordant pairs & Pair with reversed order & Top rank unchanged\\
\midrule
GoogLeNet & 5/6 & Grad-CAM and Grad-CAM++ & Yes\\
ResNet-50 & 6/6 & None & Yes\\
EfficientNet-B0 & 5/6 & Grad-CAM and SHAP-BPT & No\\
\bottomrule
\end{tabular*}
\end{minipage}\par
\begin{multicols}{2}\linespread{1.08}\selectfont\setlength{\parskip}{4pt}
\subsection{Spatial attribution patterns}
The two fields in Figure~\ref{fig:maps} illustrate how the spatial distribution of attribution varied for a given input. In the healthy blood field (A), the four ResNet-50 maps overlapped the central dark-staining cell. For GoogLeNet, the gradient maps highlighted this cell, whereas the most prominent SHAP-BPT region lay near the upper edge. The EfficientNet-B0 gradient maps also highlighted regions below the central cell.

In the multiple myeloma field (B), the GoogLeNet Grad-CAM map highlighted a band across the lower portion of the cell cluster. Grad-CAM++ extended into the upper half of the field. For ResNet-50 and EfficientNet-B0, the gradient maps overlapped the central cluster, with additional foci at the lower left and upper edge, respectively. The upper-edge region was also prominent in the EfficientNet-B0 SHAP-BPT map. LIME highlighted part of the same region for EfficientNet-B0.
\end{multicols}\medskip
\noindent\begin{minipage}{\linewidth}
\centering
\newcommand{\maphead}[1]{\multicolumn{2}{@{}l}{\bfseries\large #1}\\[2pt]
\textbf{Model} & \makebox[430pt]{\makebox[86pt]{Input}\makebox[86pt]{Grad-CAM}\makebox[86pt]{Grad-CAM++}\makebox[86pt]{LIME}\makebox[86pt]{SHAP-BPT}}\\[2pt]}
{\sffamily\small\setlength{\tabcolsep}{2pt}
\resizebox{.90\linewidth}{!}{\begin{tabular}{@{}lc@{}}
\maphead{A\quad Healthy blood cells}
GoogLeNet & \raisebox{-.5\height}{\includegraphics[width=430pt,trim=0bp 839bp 0bp 60bp,clip]{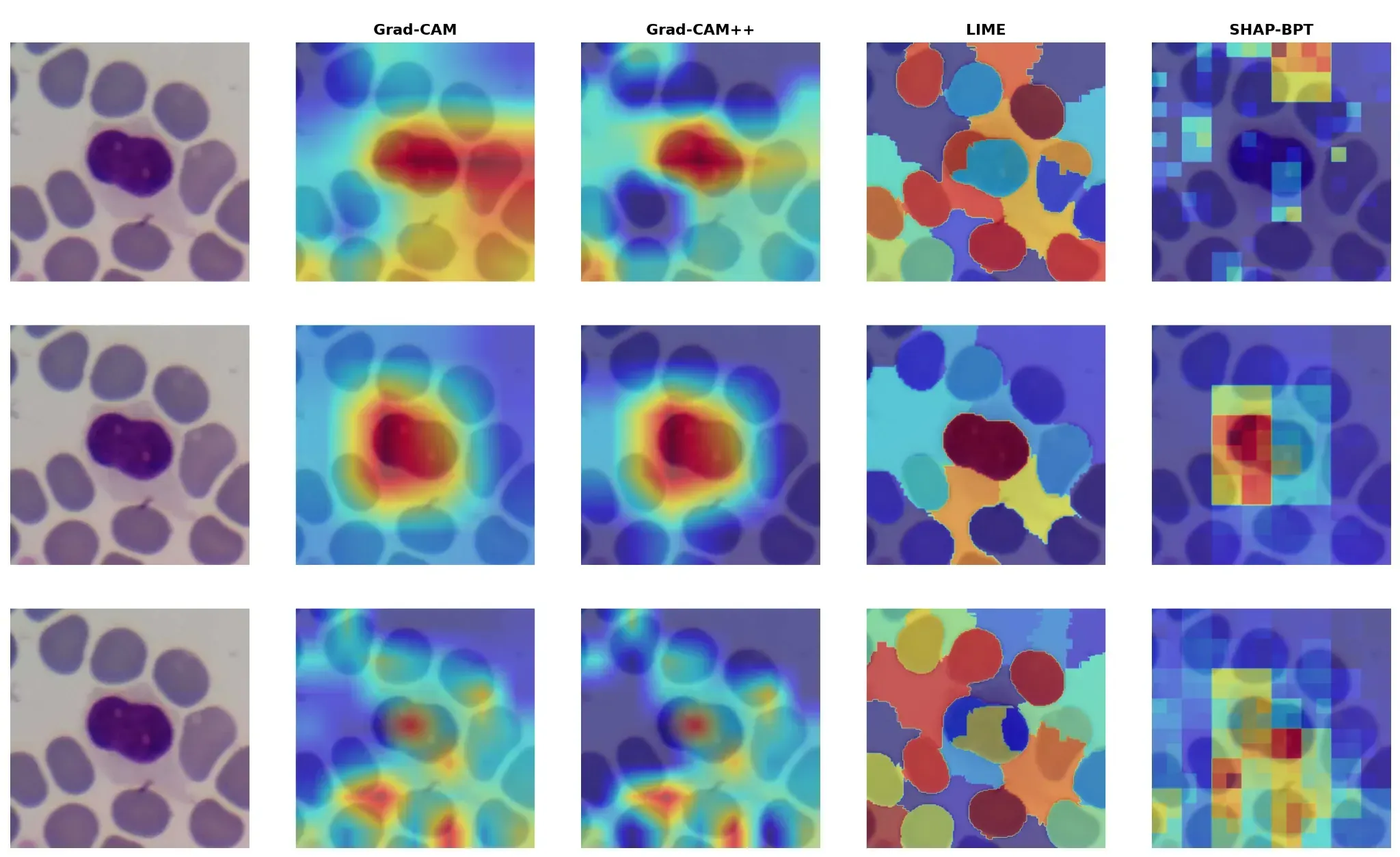}}\\\noalign{\vskip 6pt}
ResNet-50 & \raisebox{-.5\height}{\includegraphics[width=430pt,trim=0bp 425bp 0bp 473bp,clip]{images/healthy.png}}\\\noalign{\vskip 6pt}
EfficientNet-B0 & \raisebox{-.5\height}{\includegraphics[width=430pt,trim=0bp 10bp 0bp 887bp,clip]{images/healthy.png}}\\\noalign{\vskip 6pt}
\noalign{\vskip 5pt}
\maphead{B\quad Multiple myeloma}
GoogLeNet & \raisebox{-.5\height}{\includegraphics[width=430pt,trim=0bp 797bp 0bp 58bp,clip]{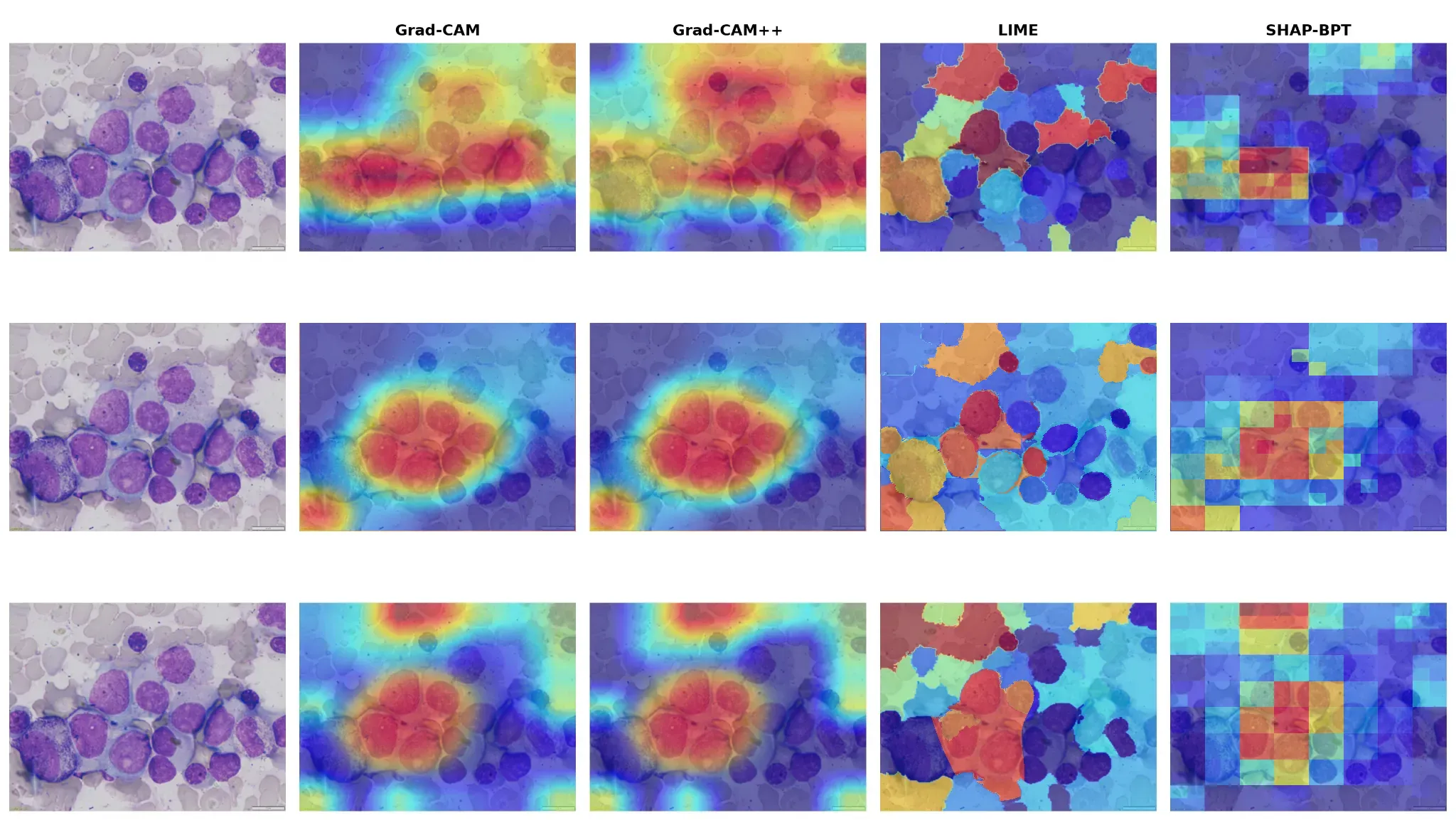}}\\\noalign{\vskip 6pt}
ResNet-50 & \raisebox{-.5\height}{\includegraphics[width=430pt,trim=0bp 404bp 0bp 452bp,clip]{images/myeloma.png}}\\\noalign{\vskip 6pt}
EfficientNet-B0 & \raisebox{-.5\height}{\includegraphics[width=430pt,trim=0bp 10bp 0bp 845bp,clip]{images/myeloma.png}}\\\noalign{\vskip 6pt}
\end{tabular}}}\par\smallskip
\captionof{figure}{Predicted-class attribution maps for (A) a healthy blood cell image and (B) a multiple myeloma image. Each row shows the input and four explanations for one classifier. Panel labels indicate the reference class. Colors represent relative attribution within each map and cannot be compared quantitatively across maps.}
\label{fig:maps}
\end{minipage}
\par

\vspace{6pt}
\noindent\begin{minipage}[t]{.482\linewidth}
\linespread{1.045}\selectfont
\section{Discussion}
\begingroup
\setlength{\parskip}{3.5pt}
The higher precision of ResNet-50 for multiple myeloma was partly attributable to its classification of lymphoma images. Unlike GoogLeNet and EfficientNet-B0, ResNet-50 assigned\par
\endgroup\end{minipage}\hfill%
\raisebox{-6.8pt}{%
\begin{minipage}[t]{.482\linewidth}
\linespread{1.045}\selectfont
\noindent no lymphoma images to the myeloma category. This difference helps explain why the largest advantage in class-specific F1 occurred in multiple myeloma even though lymphoma images accounted for at least half of the difference \mbox{in total errors.}
\end{minipage}}\par
\clearpage
\begin{multicols*}{2}\raggedcolumns\linespread{1.045}\selectfont
\begingroup\setlength{\parskip}{3.5pt}
\noindent Examining the direction of these errors also clarifies the role of visual attribution. In a misclassified field, a faithful explanation can identify regions influencing the erroneous prediction even when their relevance to the reference diagnosis remains uncertain.

\subsection{Multiclass classification performance}
The three lymphoma subtypes accounted for 2,250 of the 4,909 test images, giving performance on tissue sections considerable weight in the overall accuracy estimate. The ranking of the networks persisted when macro F1 assigned equal weight to each category, and ResNet-50 achieved the highest F1 in all seven categories. Within this collection, ResNet-50 made 37 fewer errors than GoogLeNet and 58 fewer than EfficientNet-B0. The corresponding differences in errors among the three lymphoma subtypes were 24 and 47 (Figure~\ref{fig:cm}). Thus, most of the advantage on tissue images arose from the ability to distinguish subtypes within a single collection, where all three categories shared the same specimen type. The comparison reflects the performance of the trained networks under a common optimization schedule. Differences in the layers selected for fine-tuning preclude attributing the advantage of ResNet-50 to residual connections alone.

The distinction between errors within and across specimen types is relevant to earlier work on lymphoma classification. Ogundokun et al.~\cite{ogundokun} reported high accuracy in classifying the same three lymphoma subtypes in a balanced collection of tissue images. Extending the set of candidate labels to include malignancies represented by other specimen types exposed an additional source of error. GoogLeNet assigned 13 lymphoma images to multiple myeloma and EfficientNet-B0 assigned 11, whereas ResNet-50 made no such assignments. These counts represent a small fraction of the lymphoma collection but account for 43.3\% and 30.6\% of the false-positive myeloma predictions made by GoogLeNet and EfficientNet-B0, respectively. The effect of these errors on myeloma precision was particularly pronounced because only 193 test images belonged to that category.

The difference in myeloma F1 between ResNet-50 and GoogLeNet was driven primarily by precision. ResNet-50 identified four additional myeloma images while producing 18 fewer false positives, 13 of which were attributable to the difference in lymphoma assignments. Even with a recall of 98.96\%, multiple myeloma remained the category with the lowest F1 score for ResNet-50. Wang et al.~\cite{wang} reported a different pattern, with higher F1 for myeloma than for lymphoma in a study incorporating bone marrow, peripheral blood and clinical information. Differences in the available specimens and competing diagnoses limit direct comparisons across these tasks. Within the present study, all networks received the same selective augmentation, so its contribution to myeloma recall cannot be isolated.

For ResNet-50, chronic leukemia was the source of ten of the twelve false-positive myeloma predictions. These ten cases, together with 15 chronic leukemia images classified as acute leukemia, accounted for all 25 missed chronic leukemia images. ResNet-50 consequently had slightly lower recall for chronic leukemia than the other networks. Its higher F1 score for this category reflected greater precision, largely because fewer acute leukemia images received the chronic label. ResNet-50 confused acute and chronic leukemia in 34 images, compared with 42 for GoogLeNet and 38 for EfficientNet-B0. The relatively small number of errors elsewhere explains why this pair accounted for the largest proportion of total errors in ResNet-50 despite the lower absolute count.

The recurring difficulty in distinguishing acute from chronic leukemia may partly reflect the limited cellular context of a single microscopic field. Chainani et al.~\cite{chainani} used the distribution of cell types to classify leukemia subtypes, and Singi et al.~\cite{singi} aggregated evidence across individual cells to characterize entire smears. A field may contain only a small sample of the cell populations that inform a smear-level assessment. Dasdelen et al.~\cite{dasdelen} similarly found that performance varied with the visibility of disease-associated abnormalities in peripheral blood. In the present collection, the broad acute and chronic labels provide no information on lineage, limiting the interpretation of these errors in terms of specific cellular phenotypes.

\subsection{Interpretation of visual explanations}
The value of examining individual fields depends on the distinction between the morphology associated with the reference diagnosis and the image regions influencing the classifier. For a chronic leukemia image assigned to multiple myeloma, an explanation of the myeloma score can reveal the network's sensitivity to regions associated with the error. An explanation of the chronic leukemia score would address a different aspect of the same image. Fixing the target to the original prediction throughout perturbation preserved this distinction even when masking changed the highest-scoring class.

Across the class-balanced evaluation subset, deletion of regions prioritized by SHAP-BPT yielded the lowest mean area under the probability curve for all three networks. For GoogLeNet and ResNet-50, restoring these regions to a blurred image also produced the greatest average recovery of the predicted-class probability. For EfficientNet-B0, however, Grad-CAM yielded greater recovery. One possible explanation is that neighboring cells provide overlapping information when a region is removed from an intact field, whereas restoration begins with much of the surrounding morphology obscured. The use of different baselines for insertion and deletion prevents separation of this contextual effect from that of the masking procedure.

The dependence of attribution scores on the evaluation procedure is consistent with Gevaert et al.~\cite{gevaert}, who reported variation across metrics and datasets, and with the sensitivity to pixel ordering and masking described by Gomez et al.~\cite{gomez}. In leukemia imaging, Ashikuzzaman et al.~\cite{ashik} compared perturbation scores across classifiers. Holding the classifier, image and target fixed in the present analysis permitted comparison of alternative explanations for each prediction. Although the rankings agreed for five of six method pairs for GoogLeNet and EfficientNet-B0, only the reversal for EfficientNet-B0 affected the leading method. The small differences between some mean scores further limit the conclusions that can be drawn about consistency across individual images.

The two fields in Figure~\ref{fig:maps} illustrate why the spatial distribution of attribution merits separate examination. The ResNet-50 maps overlapped the central cell in the healthy field, while several EfficientNet-B0 maps highlighted the upper edge of the myeloma field in addition to the central cluster. The aggregate perturbation scores cannot establish the relative influence of these regions on an individual prediction. Their diagnostic relevance is a separate consideration that could be assessed against expert annotations, as in the localization analysis of Jammal~\cite{jammal} in acute lymphoblastic leukemia.

\subsection{Limitations and future work}
The present framework characterizes hematological malignancies at the individual microscopic image level, where the available morphological information is confined to a single field of view. Future research could extend the framework through multiple-instance learning to integrate complementary morphological features across multiple fields from the same specimen, enabling specimen-level classification and hierarchical explanations of the cellular and spatial features underlying model predictions.
\par\endgroup

\section{Conclusion}
ResNet-50 achieved the highest F1 score in each of the seven hematological image categories, with an overall accuracy of 98.68\% and a macro F1 score of 98.49\% on 4,909 held-out images. Analysis of the confusion matrices linked two findings that aggregate performance measures obscured. More accurate classification of lymphoma images accounted for half of the difference in total errors relative to GoogLeNet and 58\% of the difference relative to EfficientNet-B0. Unlike either comparator, ResNet-50 assigned no lymphoma images to multiple myeloma, which contributed to its higher precision for this less prevalent category. Across all three networks, acute and chronic leukemia remained the most frequently confused pair.

The attribution analysis extended the comparison from the labels assigned to each field to the regions influencing those predictions. Across 175 images sampled equally from the seven categories, masking regions prioritized by SHAP-BPT yielded the lowest mean deletion AUC for all three networks. Restoring these regions also yielded the highest mean insertion AUC for GoogLeNet and ResNet-50, whereas Grad-CAM ranked first for EfficientNet-B0. The choice of attribution method therefore depended on the classifier and on the response measured during perturbation. This distinction is particularly relevant to the interpretation of misclassified fields, where a faithful explanation may identify regions that support an erroneous prediction. Establishing the diagnostic relevance of those regions requires an independent assessment of the underlying cellular morphology.
\par

\par\addvspace{5pt}
\noindent\rule{\linewidth}{0.4pt}\par
\linespread{1}\fontsize{8}{10}\selectfont
\setlength{\parskip}{0pt}
\newcommand{\closingheading}[1]{\par\addvspace{13pt}\noindent\textbf{#1}\par\nobreak\vspace{4pt}\noindent\ignorespaces}
\closingheading{Acknowledgements}
The authors received no funding for the preparation of this manuscript.\par
\closingheading{Disclosure}
This study used publicly available, anonymized images. The investigators had no direct contact with participants and collected no new patient data.\par
\closingheading{Conflicts of Interest}
The authors declare no competing interests.\par
\closingheading{Data Availability Statement}
The source collections are identified in Section~3.1. Further information on image processing and experimental procedures is available from the corresponding author upon reasonable request.\par

\renewcommand{\bibfont}{\normalfont\fontsize{8.8}{10.5}\selectfont}
\renewcommand{\bibsection}{\par\addvspace{14pt}\noindent\textbf{References}\par\nobreak\vspace{4pt}}
\makeatletter
\def\@bibsetup#1{\setlength{\leftmargin}{0pt}\setlength{\labelwidth}{0pt}\setlength{\labelsep}{0pt}\setlength{\parsep}{0pt}\setlength{\topsep}{0pt}}
\def\@biblabel#1{#1.\thinspace}
\makeatother
\renewcommand{\UrlFont}{\normalfont}

\end{multicols*}
\clearpage
\end{document}